\pdfoutput=1

\documentclass[10pt,twocolumn,letterpaper]{article}

\usepackage[pagenumbers]{wacv} 

\usepackage{graphicx}
\usepackage{multirow}
\usepackage{booktabs}

\definecolor{wacvblue}{rgb}{0.21,0.49,0.74}
\usepackage[pagebackref,breaklinks,colorlinks,allcolors=wacvblue]{hyperref}

\def\wacvPaperID{1152} 
\def\confName{WACV}
\def\confYear{2027}

\title{EDMTracker: Event-based Dense 3D Tracking of Any Point with Global State-space Mixing}

\author{Dipon Kumar Ghosh \qquad Simon Hadfield\\
University of Surrey\\
Guildford, Surrey, UK\\
{\tt\small \{d.ghosh, s.hadfield\}@surrey.ac.uk }
}

\begin{document}



\makeatletter
\g@addto@macro\@maketitle{%
  \begin{center}
  \vspace{-0.5cm}
    \includegraphics[width=0.8\textwidth,keepaspectratio]{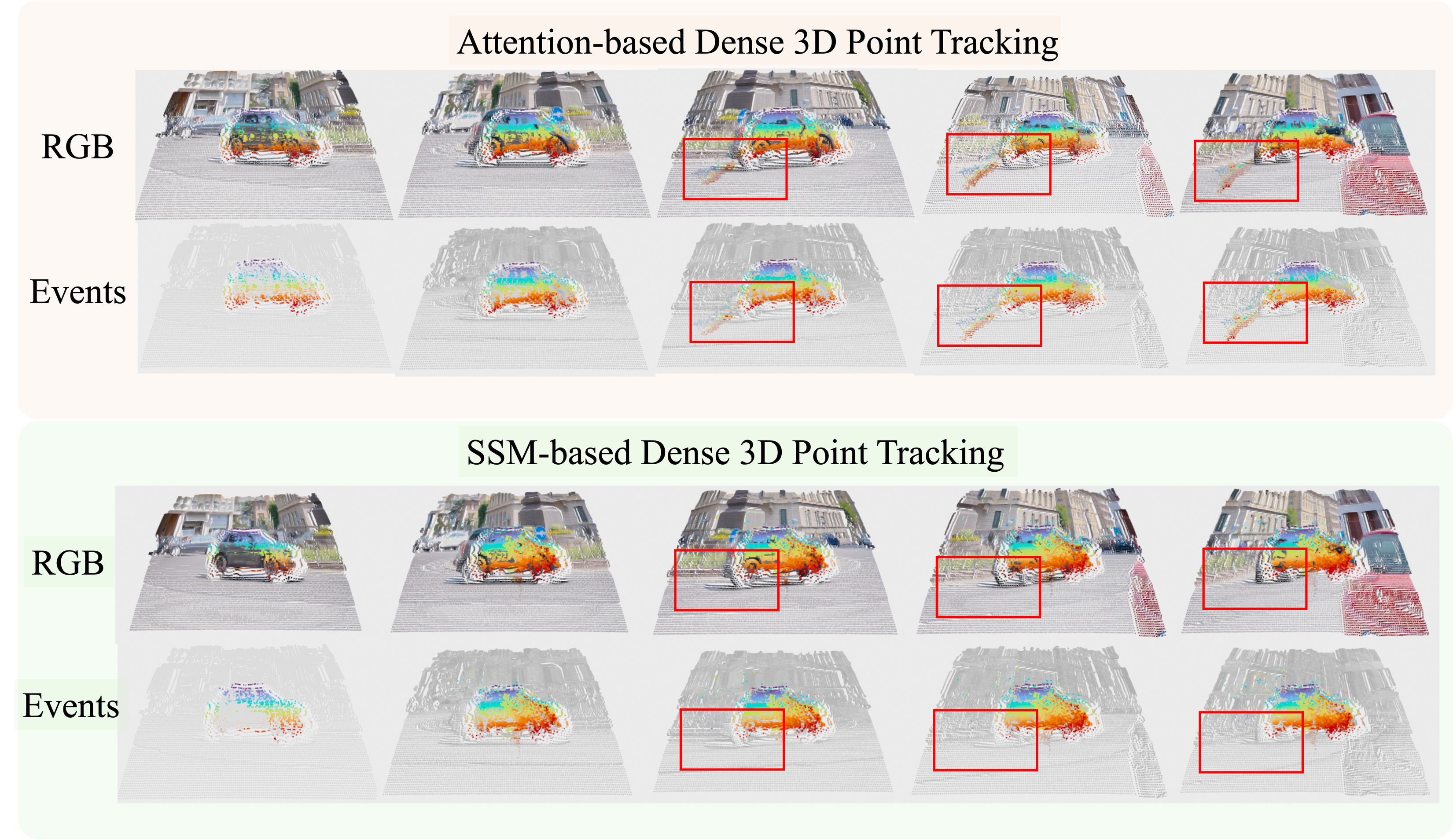}
    \captionsetup{type=figure,hypcap=false}
    \caption{Dense 3D tracking comparison between attention- and SSM-based models. The Mamba-based tracker maintains more consistent object trajectories and 3D structure across time. RGB frames are solely for visual reference.}
    \label{fig:teaser}
  \end{center}
}
\makeatother

\maketitle
\begin{abstract}

Despite recent progress in tracking any point, extending to dense 3D motion tracking remains challenging, particularly over long sequences. 
Recent event-based methods address difficult illumination and fast motion, but remain restricted to sparse 2D tracking.
We introduce EDMTracker, the first event-based framework for dense 3D point tracking across entire sequences with monocular depth prior. 
It pairs the fine temporal resolution and broad dynamic range of event sensing with global context to handle fast motion and sparse, asynchronous events.
Our key contribution is a novel state-space tracking architecture that replaces costly attention-based temporal refinement with Mamba-style sequence modeling, together with a coordinate-projected global mixer for spatial communication. 
To support this we provide a new data generation pipeline and broad dataset, which allows EDMTracker to generalize without fine-tuning across a wide range of prior benchmarks, while improving average Jaccard by 10\% over the frame-based baseline and 4.5\% over the event-based counterpart. Project webpage: \textcolor{Aquamarine}{https://diponghosh.github.io/edmtracker}.

\end{abstract}
    
\vspace{-0.5cm}
\section{Introduction}
\label{sec:intro}
Point tracking with event cameras has recently attracted growing interest, because the sensor's high temporal resolution and high dynamic range let it handle the rapid motion and challenging illumination that blur or saturate conventional frame-based cameras \cite{tapvid, harley2022particle, sand2008particle, etap}.
By asynchronously recording per-pixel intensity changes rather than full frames, event cameras provide motion cues that suit applications such as robotics, action recognition, and long-range motion analysis \cite{chen2024leap, vecerik2024robotap, depth_cue, two_stage, deblur}.
The broader goal, however, is to recover not just sparse correspondences but dense, long-range 3D trajectories, which remains challenging under occlusion, fast motion, and difficult illumination.

Despite the sensor's advantages, event-based tracking remains limited in several key ways.
Existing dense motion methods such as optical flow and scene flow are typically short-range, while point-tracking methods that preserve long-term consistency are often sparse or computationally expensive when extended densely. \cite{teed2020raft, xu2022gmflow, huang2022flowformer, liu2019flownet3d, yang2020upgrading}
This is because most such pipelines rely on attention-based refinement to model interactions among trajectories, which scales quadratically \cite{cotracker, karaev2025cotracker3, spatialtracker, tapip3d, alltracker}. 

{To address these issues, we introduce EDMTracker, which, to the best of our knowledge, is the first event-based framework for dense 3D tracking of any point (Fig.~\ref{fig:teaser}). The technique relies only on event data and a monocular depth prior (which may be estimated from RGB or also from pure events).}
The method uses Mamba-style sequence modeling for efficient temporal refinement and a coordinate-projected global mixer to maintain spatial communication across dense trajectories. A hybrid scanning strategy further improves information flow across both nearby regions and long-range motions.

Building a dense event-based 3D tracker also introduces an additional data challenge.
Supervised training has played an important role in motion estimation because synthetic renderings can provide dense ground-truth motion that is difficult to obtain in real data \cite{dosovitskiy2015flownet, teed2020raft}. 
For event-based vision, high-frame-rate videos or synthetic renderings can be converted into event streams through simulation, enabling progress in event-based optical flow and sparse feature tracking \cite{gehrig2024dense, messikommer2023data, Tides}.
However, existing event datasets often rely on simplified 2D object motion and therefore lack the realism needed for dense 3D tracking \cite{etap}.
Moreover, events depend directly on the underlying motion rather than only on scene appearance, so the same visual scene can produce substantially different event patterns under different camera or object motions \cite{alzugaray2022event}.
This motion-dependent sensing makes robust feature learning especially difficult.

To train EDMTracker, we therefore developed a new synthetic dataset, generated by a pipeline that combines Kubric \cite{kubric} and Vid2e \cite{vid2e}.
We further train sparse and dense tracking jointly on this dataset, encouraging both reliable point-level correspondence and coherent dense motion estimation.
Together, these design choices target the central challenge of dense event-based 3D tracking: maintaining long-range trajectory consistency while remaining efficient and robust to sparse, asynchronous event measurements.

We summarize our main contributions as follows:
\begin{itemize}
    \item {The first event-based dense 3D point tracking method with SOTA results on sparse and dense tracking tasks in both 2D and 3D space, using a monocular depth prior.}
    \item A novel state-space modeling architecture for efficient temporal and global spatial feature communication.
    \item A new synthetic dataset, EventKubric3D, for event-based dense 3D tracking with a robust ablation study for key design choices.
\end{itemize}
\section{Related Work}
\label{sec:related_work}

\begin{figure*}[!ht]
    \centering
    \includegraphics[width=\linewidth]{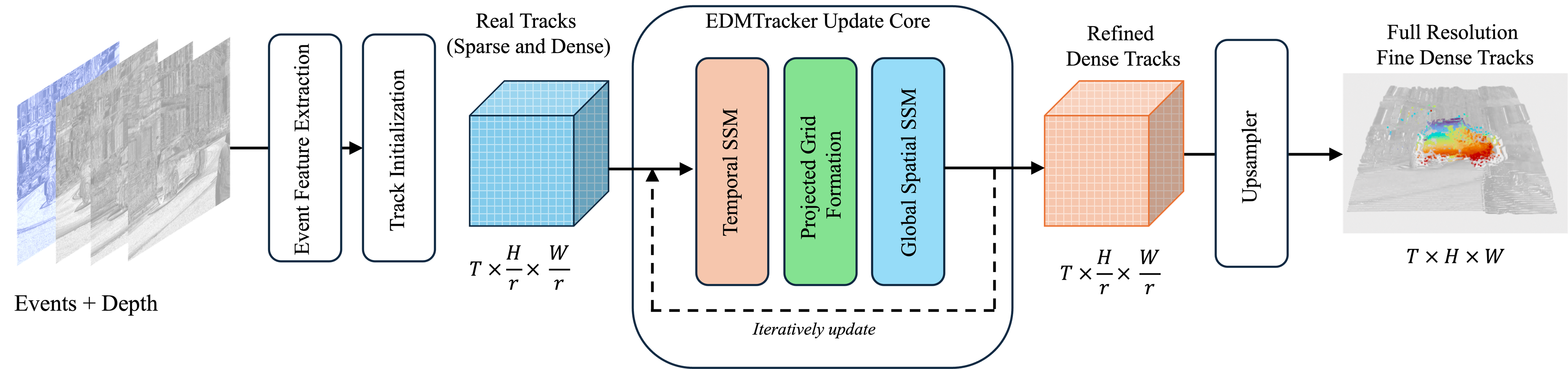}
    \caption{Overview of the proposed EDMTracker pipeline. EDMTracker takes Events and depth maps as input and achieves efficient dense 3D tracking with temporal and global spatial mamba in a coarse-to-fine strategy.}
    \label{fig:method_overview}
    \vspace{-0.4cm}
\end{figure*}

\noindent \textbf{Point Tracking.} Point tracking estimates long-term motion trajectories of points across a video. 
Early work such as Particle Video \cite{sand2008particle} represented video motion using particle trajectories, while TAP-Vid \cite{tapvid} introduced a benchmark and the TAPNet baseline based on correlation features. 
PIPs \cite{harley2022particle} revisited particle-style tracking with iterative trajectory refinement over fixed temporal windows, but its limited spatial reasoning makes occlusion handling difficult.

Later methods improved tracking by supporting variable-length videos \cite{doersch2023tapir} and jointly modeling multiple points with temporal and spatial attention \cite{cotracker}. 
Recent 3D trackers such as SceneTracker \cite{scenetracker} and SpatialTracker \cite{scenetracker} incorporate depth information, but their cross-track attention becomes expensive for dense tracking. 
Recent dense trackers further extend this direction: AllTracker \cite{alltracker} estimates high-resolution dense correspondences by combining spatial convolution with temporal attention, while DELTA \cite{delta} lifts dense tracking to 3D using global-local attention and a transformer-based upsampler. However, these attention-heavy designs remain costly for dense full-resolution tracking.

\noindent\textbf{Event Camera-based Motion Estimation.} 
Despite recent progress, frame-based tracking remains limited by sensor constraints such as low temporal resolution, motion blur, and saturation under difficult lighting. 
Event cameras address many of these issues by asynchronously recording brightness changes with high temporal resolution, high dynamic range, and reduced motion blur \cite{lichtsteiner2008asynchronous, posch2008asynchronous, gallego2020event, shiba2023event}.
Early event-based tracking methods mainly focused on simple targets, such as blobs or geometric patterns, using ICP, EM, or multi-hypothesis tracking to estimate feature motion from spatio-temporal event volumes \cite{litzenberger2006embedded, ni2015visual, kueng2016low, zhu2017event, alzugaray2018ace}. 
However, event-based tracking remains challenging because event appearance varies with camera and object motion, making purely appearance-based tracking unreliable. 
Prior work has explored appearance refinement \cite{alzugaray2018ace, tedaldi2016feature}, auxiliary motion-invariant cues \cite{gehrig2018asynchronous, gehrig2020eklt}, and learning-based methods to improve robustness \cite{chiberre2021detecting, liu2024tracking, manderscheid2019speed, messikommer2023data}. 
More recently, ETAP \cite{etap} extended tracking-any-point to event cameras by learning motion-robust correlation features from event streams, demonstrating the potential of event-based sensing for point tracking under challenging motion and illumination. 
MATE~\cite{han2025mate} improves event-based point tracking through motion-augmented temporal consistency, while E-3DTrack~\cite{li2024e3dtrack} investigates 3D feature tracking directly from event-camera measurements.

However, these current event-based trackers mainly focus on sparse 2D point trajectories. 
In contrast, our method targets event-native dense 3D tracking and is designed to better exploit the temporal structure of event streams.
\section{Method}
\label{sec:method}

We propose EDMTracker, an event-based dense 3D any-point tracker that estimates the trajectory and visibility of arbitrary points in 3D space from an event stream (Fig.~\ref{fig:method_overview}).


\noindent \textbf{Event Representation.} An event camera produces an asynchronous event stream whenever the log-intensity change at a pixel exceeds a contrast threshold \cite{gallego2020event}. 
Each event is represented as \(e_k = (x_k, y_k, t_k, p_k)\), for \(k = 1,\ldots,\mathcal{N}\), where \(\mathcal{N}\) denotes the total number of events, \((x_k,y_k)\) is the pixel location, \(t_k\) is the timestamp, and \(p_k \in \{-1,1\}\) indicates the polarity of the brightness change. 
To support learning-based modeling, the event stream is organized into a structured tensor representation.
We adopt a mixed-density event representation, where multiple event windows with different densities are constructed around each timestep to better capture motion at different temporal scales \cite{nam2022stereo}.
Each window is divided into \(B\) temporal bins, and events within each bin are accumulated according to their spatial location and polarity. 
The representations from different densities and temporal bins are then concatenated to form
\(\mathcal{E}_t \in \mathbb{R}^ {B \times H \times W}\). 
Stacking these representations over time gives the event tensor \(\mathcal{E} = \{\mathcal{E}_t\}_{t=1}^{T} \in \mathbb{R}^{T \times B \times H \times W}\), where \(H\) and \(W\) denote the spatial resolution, \(T\) denotes the temporal resolution and \(B\) encodes the event-bin dimension. 
This preserves the asynchronous motion cues of event data while providing a dense tensor format suitable for spatio-temporal tracking.
At each timestep, a small convolutional network compresses the $B$ event maps into one channel, followed by a  encoder that produces $\Phi_t \in \mathbb{R}^{C \times H/4 \times W/4}$ and a multi-scale feature pyramid.

\begin{figure*}[!ht]
    \centering
    \includegraphics[width=\textwidth]{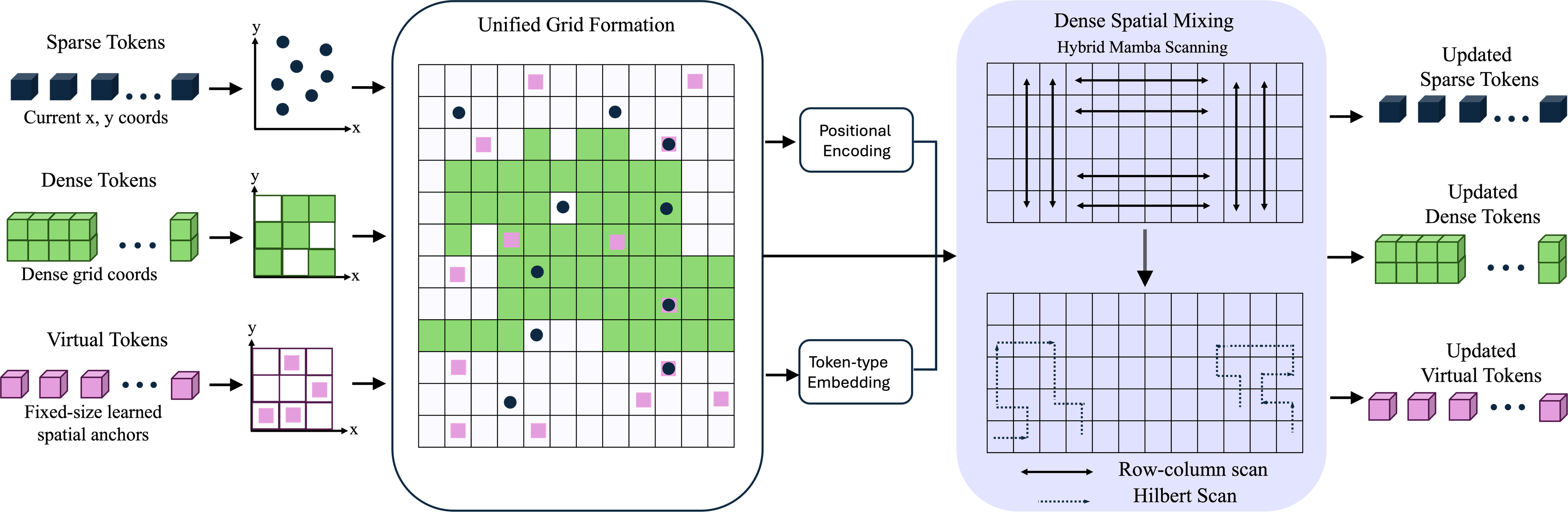}
    \caption{Grid formation for global state-space mixing. Sparse, dense, and virtual track tokens are projected into a shared spatial grid using their image-plane coordinates. This grid preserves spatial structure and enables the state-space mixer to exchange information across both local and long-range regions through hybrid scanning, where the grid is first traversed in a row-column order and then refined using Hilbert scanning. }
    \label{fig:global_mixing}
\end{figure*}

\noindent \textbf{Problem Overview.} Our method takes an event sequence and temporally aligned depth maps as input, represented by \(\mathcal{E} \in \mathbb{R}^{T \times B \times H \times W}\) and \(\mathcal{D} \in \mathbb{R}^{T \times H \times W}\), respectively.
{The depth maps are source-agnostic can be acquired by any off-the-shelf monocular depth estimation method, and are not encoded.
It is only sampled at point locations, so it acts as a per-point geometric
prior for 3D lifting.}
Given this input, the model estimates a dense, occlusion-aware 3D trajectory field \(\mathcal{P} \in \mathbb{R}^{T \times H \times W \times 4}\), where each trajectory element \(\mathbf{p}_{t,u,v} = (u_t, v_t, z_t, o_t)\) describes the predicted state at time \(t\) of the pixel initialized at location \((u,v)\) in the first timestep of the sequence.
Here, \((u_t, v_t)\) denotes the image-plane position, \(z_t\) represents the estimated depth, and \(o_t \in \{0,1\}\) indicates whether the point is visible.
Thus, the method produces dense 3D point tracks directly from event data while accounting for occlusions over time.


\subsection{Preliminary: Iterative Point Tracking}
EDMTracker builds on the common formulation of modern point trackers, where tracking is posed as iterative refinement of a set of query trajectories within a temporal window \cite{cotracker, delta, alltracker}. 
Specifically, the models operate on a set of initial trajectories \(\mathcal{P}_i\), where \(i\) indexes each trajectory and \(\mathcal{P}_i = [\mathbf{p}_i^1, \mathbf{p}_i^2, \ldots, \mathbf{p}_i^T]\). 
Each trajectory state is defined as \(\mathbf{p}_i^t = (u_i^t, v_i^t, d_i^t, o_i^t)\), representing the image position, depth, and visibility of the \(i\)-th point at timestep \(t\). 
The initial trajectory is commonly constructed by repeating the first-frame state across time, i.e., \((u_i^t, v_i^t, d_i^t, o_i^t) = (u_i^1, v_i^1, d_i^1, 1)\), assuming that each point starts from its first-frame location and is initially visible.

The tracker then repeatedly updates these trajectories, each consisting of a list of tokens
{For each point and timestep, a token contains its template feature, multi-scale local correlation features, depth cues, visibility, and displacement from the initial position. 
Absolute positional and temporal encodings are then added, yielding a compact representation of the point's appearance, motion, geometry, and visibility.}
\(
\mathbf{G}_i = [\mathbf{G}_i^1, \mathbf{G}_i^2, \ldots, \mathbf{G}_i^T]
\),
where each token \(\mathbf{G}_i^t\) encodes the trajectory state at timestep \(t\), including appearance features \(\mathbf{F}_i^t\), correlation features \(\mathbf{C}_i^t\), depth \(\mathbf{D}_i^t\), visibility \(o_i^t\), and relative displacement from the initial position:
\begin{equation}
\mathbf{G}_i^t =
[\mathbf{F}_i^t, \mathbf{C}_i^t, \mathbf{D}_i^t, o_i^t, \gamma(\mathbf{x}_i^t-\mathbf{x}_i^1)] + \gamma_{\mathrm{pos}}(\mathbf{x}_i^t) + \gamma_{\mathrm{time}}(t),
\label{eq:gi}
\end{equation}
where \(\gamma(\cdot)\), \(\gamma_{\mathrm{pos}}(\cdot)\), and \(\gamma_{\mathrm{time}}(\cdot)\) denote positional encodings for relative displacement, absolute position, and time, respectively. 

\noindent \textbf{Limitations in dense tracking.} In most cases, trajectory tokens are iteratively refined by a transformer \(\Phi\), which predicts updates to both point positions and track features \cite{delta}.
\begin{equation}
\{\Delta \mathbf{x}_i^t\}, \{\Delta \mathbf{F}_i^t\} = \Phi({\mathbf{G}_i}).
\label{eq:trans}
\end{equation}
Visibility \(o_i^t\) is predicted at the final iteration, once the trajectory locations have been refined.

Applying spatial self-attention over all $N$ track tokens in each of $T$ frames has cost $O(TN^2)$, which is impractical for dense point tracking. 
CoTracker \cite{cotracker} reduces this by introducing $K$ virtual tracks, performing cross-attention between real and virtual tracks and self-attention only among virtual tracks, giving approximately $O(2TKN + TK^2 + KT^2)$ with $K \ll N$.
However, for dense high-resolution tracking, $N$ is still very large; grouping pixels into disjoint sets further reduces cost but prevents interaction across groups, limiting global consistency. 
DELTA \cite{delta} mitigates this by tracking on a reduced-resolution dense grid and upsampling to high resolution, but its spatial transformer still uses attention-based global mixing, so the spatial communication remains quadratic in the number of coarse tokens.

\subsection{Global mixing with state-space model}
In this work, we propose global state-space mixing for temporal and spatial communication.
The core idea is to preserve the iterative point-tracking formulation while enabling efficient feature communication between tokens. 
Instead of applying full spatial attention over sparse, dense, and virtual trajectory tokens, we project them into a shared coordinate-aware grid and apply a global state-space mixer over the projected grid (Fig.~\ref{fig:global_mixing}).
This converts global spatial communication from quadratic token interaction to linear sequence mixing while preserving the spatial structure required for dense tracking. This also helps encode the inductive bias that local tracks are more likely to be correlated, without enforcing a hard boundary on the information flow.

\noindent \textbf{Temporal state-space mixing} is used to propagate information along each trajectory over time. 
For a given track token, the model observes a sequence of hidden states, \(\mathcal{H}_i\) across the temporal window \(T\), where each state represents the current estimate of that point at a particular frame. 
We process this sequence with a state-space mixer, which maintains a recurrent hidden state and selectively carries motion and appearance information through time.
\begin{equation}
\tilde{\mathcal{H}_i} = SSM_t(\mathcal{H}_i)
\label{eq:mamba_time}
\end{equation} 
This allows each track to use both past and future context while scaling linearly with the temporal window length. 
Such temporal propagation is particularly important for event-based tracking, where observations are sparse and motion-triggered, and a point may only produce reliable evidence at a subset of frames.

\noindent \textbf{Spatial state-space mixing} is used to enable information propagation across different track tokens within each frame. 
Unlike temporal mixing, which operates along the trajectory of a single point, spatial mixing enables sparse query tracks, dense grid tracks, and virtual memory tracks to communicate through a shared coordinate space, modulated by their locality.
Concretely, sparse tokens are the arbitrary query points we wish to track, dense tokens come from a low-resolution dense grid, and virtual tokens are learned global-memory anchors shared across the frame.

We first project all these real and virtual track tokens into a unified spatial grid of size \(H_g \times W_g\) according to their current image coordinates. 

\textbf{Sparse tokens} correspond to the arbitrary query points being tracked and contribute query-specific evidence. 
For a sparse token at coordinate \(p_i^s = (u_i, v_i)\), we map its coordinate from the feature plane of size \(H_s \times W_s\) to shared grid coordinates,
\begin{align}
g_x^i = u_i \frac{W_g - 1}{W_s - 1}, 
g_y^i = v_i \frac{H_g - 1}{H_s - 1}.
\end{align}
Since projected token coordinates are continuous, a token does not necessarily fall exactly on a grid cell.
We therefore bilinearly splat each sparse token into its four neighboring grid cells, using weights determined by its relative horizontal and vertical offsets within the cell. 
This soft assignment preserves sub-grid coordinate information and avoids unstable hard assignment to a single cell.
\begin{align}
x_0^i &= \left\lfloor g_x^i \right\rfloor,
&
x_1^i &= \min\left(x_0^i + 1, W_g - 1\right), \\
y_0^i &= \left\lfloor g_y^i \right\rfloor,
&
y_1^i &= \min\left(y_0^i + 1, H_g - 1\right).
\end{align}
Finally, for each neighboring cell \(j\), we add the token's feature, weighted by its bilinear interpolation weight. 
A learned ``type'' embedding is added to indicate that this contribution comes from a sparse token. 
We also accumulate the interpolation weights and normalize each grid cell by the total weight, producing a stable weighted average when multiple tokens project to the same cell.

\begin{equation}
\mathcal{G}^s_j =
  \frac{
  \sum_{i \in \mathcal{N}(j)} w_{ij}^s
  \left(\mathbf{f}^s_i + e_s\right)
  }{
  \max\left(\sum_{i \in \mathcal{N}_s(j)} w_{ij}^s, 1\right)
  },
\end{equation}

where \(\mathcal{G}^s_j\) is the sparse token feature at grid cell \(j\), \(\mathcal{N}_s(j)\) is the set of sparse tokens contributing to cell \(j\), \(w_{ij}^s\) is the bilinear weight, \(\mathbf{f}^s_i\) is the token feature, and \(e_s\) is the token-type embedding.

\textbf{Dense tokens} come from a low-resolution dense crop. Unlike sparse tracks, they already have a regular spatial structure, but their current predicted coordinates may move away from their initial grid positions. Therefore, dense tokens are also projected using their current coordinates rather than by fixed index. For a dense token \(\mathbf{f}^d_i\), we use the same coordinate mapping and bilinear splatting:

\begin{equation}
\mathcal{G}^d_j =
  \frac{
  \sum_{i \in \mathcal{N}_d(j)}
  w_{ij}^d
  \left(\mathbf{f}^d_i + \mathbf{e}_{d}\right)
  }{
  \max\left(
  \sum_{i \in \mathcal{N}_d(j)} w_{ij}^d, 1
  \right)
  }, 
\end{equation}
where \(\mathcal{G}^d_j\) is the dense token feature at grid cell \(j\), \(\mathcal{N}_d(j)\) is the set of dense tokens that contribute to grid cell \(j\), \(\mathbf{f}^d_i\) is the feature of dense token \(i\), \(\mathbf{e}_d\) is the learned dense-token type embedding, and \(w_{ij}^d\) is the bilinear splatting weight.

\textbf{Virtual tokens} are learned memory slots distributed across the grid that let tracks exchange information across spatial neighbourhoods. 
Unlike sparse and dense tokens, whose continuous coordinates require bilinear splatting onto the grid, each virtual token aligns with a single grid cell by design and therefore needs no splatting; its feature is written directly into that anchor cell \(a_k\) together with a learned virtual-token type embedding.  
\begin{equation}
\mathcal{G}_{a_k}^{v}=\mathbf{f}_k^{v}+\mathbf{e}_{v},
\end{equation}
where \(a_k\) is the fixed anchor cell assigned to virtual token \(k\), \(\mathbf{f}_k^{v}\) is the feature of the virtual token, and \(\mathbf{e}_{v}\) is the learned virtual-token type embedding.

\begin{table*}[t]
\centering
\small
\caption{2D Tracking Results on TAP-Vid. We evaluate our method on the TAP-Vid benchmark under the query-first setting. Performance is measured using average Jaccard (AJ), average 2D point accuracy (APD$_{2D}$), and occlusion accuracy (OA) across 3 datasets.
}
\label{tab:tapvid_2d}
\begin{tabular}{l|ccc|ccc|ccc}
\toprule
\multirow{2}{*}{\textbf{Methods}} 
& \multicolumn{3}{c|}{\textbf{Kinetics}} 
& \multicolumn{3}{c|}{\textbf{DAVIS}} 
& \multicolumn{3}{c}{\textbf{RGB-Stacking}} \\
\cmidrule(lr){2-4} \cmidrule(lr){5-7} \cmidrule(lr){8-10}
& AJ$\uparrow$ & APD$_{2D}\uparrow$ & OA$\uparrow$
& AJ$\uparrow$ & APD$_{2D}\uparrow$ & OA$\uparrow$
& AJ$\uparrow$ & APD$_{2D}\uparrow$ & OA$\uparrow$ \\
\midrule
CoTracker + E2VID     & 42.2 & 62.3 & 79.1 & 45.6 & 65.4 & 78.7 & 58.1 & 71.1 & 77.8 \\
SpatialTracker + E2VID  & 46.7 & 63.9 & 83.9 & 58.1 & 67.3 & 81.5 & 55.5 & 68.6 & 82.6 \\
SceneTracker + E2VID    & --   & 58.5 & --   & --   & 61.8 & --   & --   & 67.4 & --   \\
DELTA + E2VID  & 46.1 & 53.7 & 75.9 & 58.2 & 65.3 & 80.1 & 71.3 & 82.6 & 87.1 \\
\midrule
E-DELTA & 48.5 & 59.5 & 80.2 & 61.2 & 73.3 & 85.7 & 68.4 & 80.1 & 85.6 \\
Ours   & \textbf{52.7} & \textbf{64.3} & \textbf{84.2} & \textbf{62.5} & \textbf{77.2} & \textbf{89.1} & \textbf{76.2} & \textbf{81.7} & \textbf{90.8} \\
\bottomrule
\end{tabular}
\end{table*}

\begin{table}[!ht]
\centering
\caption{{Point tracking on real event data (EVIMO2 dataset)}.}
\label{tab:evimo2}
\begin{tabular}{llccc}
\toprule
\multirow{2}{*}{\textbf{Method}} &
\multirow{2}{*}{\textbf{Input}} &
\multicolumn{3}{c}{\textbf{EVIMO2}} \\
\cmidrule(lr){3-5}
& & AJ$\uparrow$ & $\delta^{x}_{\mathrm{avg}}\uparrow$ & OA$\uparrow$ \\
\midrule
CoTracker3 & RGB & 47.2 & 58.8 & 66.5 \\
TAPFormer-F & RGB & 49.0 & 61.4 & 68.8 \\
DELTAv2 & RGB & 50.9 & 63.5 & 72.2 \\
\midrule
E2VID + CoTracker3 & Event & 53.1 & 66.3 & 86.1 \\
E2VID + DELTAv2 & Event & 58.3 & 68.3 & 89.1 \\
ETAP w/o FA-loss & Event & 65.5 & 78.7 & 88.4 \\
ETAP & Event & 66.1 & 78.9 & 89.5 \\
TAPFormer-E & Event & 68.5 & 76.3 & 90.0 \\
\midrule
\textbf{Ours} (zero-shot) & Event & \textbf{70.2} & \textbf{80.1} & \textbf{92.5} \\
\textbf{Ours} (finetune) & Event & \textbf{84.3} & \textbf{85.9} & \textbf{96.0} \\
\bottomrule
\end{tabular}
\end{table}

After all sparse, dense, and virtual contributions are accumulated, each grid cell is normalized, and a 2D positional encoding is then added.
This gives a spatially organized memory that contains sparse query evidence, dense local structure, and virtual global context.





Finally, the shared grid is processed by the Mamba state-space mixer. 
\begin{equation}
    G' = SSM_{s}(\tilde{G}).
\end{equation}
We use a hybrid spatial scan to combine local grid continuity with long-range spatial traversal. 
The projected grid is first processed with directional row and column Mamba scans, allowing information to propagate along horizontal and vertical neighborhoods while preserving the 2D grid structure. 
The resulting grid is then reordered using a Hilbert curve \cite{hilbert} and processed with a global Mamba scan, which provides a continuous traversal over the 2D space and enables information exchange between distant grid cells. 
This is well suited to event data, where nearby points often share local motion evidence, while spatially distant points may still be coupled by object-level or camera-induced motion.

The resulting global communication cost is \(\mathcal{O}(TN + TM)\), where \(M = H_g W_g\) is the number of grid cells.
Since \(M\) is fixed by the projected-grid resolution and independent of the number of tracked points, the mixer avoids the quadratic cost of spatial self-attention \(\mathcal{O}(TN^2)\), while retaining coordinate-aware global communication among sparse, dense, and virtual tracks.

\section{Experiments}

\label{sec:experiments}


\begin{table}[!ht]
\centering
\caption{Dense 3D tracking results on EventKubric3D. Reported runtimes measure tracker inference only and exclude preprocessing costs, including depth estimation and E2VID reconstruction..
}
\label{tab:kubric3d}
\scriptsize
\setlength{\tabcolsep}{3pt}
\resizebox{\columnwidth}{!}{
\begin{tabular}{lcccc}
\toprule
\multirow{2}{*}{\textbf{Method}} 
& \multicolumn{3}{c}{\textbf{EventKubric3D}} 
& \multirow{2}{*}{\textbf{Runtime}} \\
\cmidrule(lr){2-4}
& AJ$\uparrow$ 
& APD$_{3D}\uparrow$ 
& OA$\uparrow$ 
& \\
\midrule
E2Vid + SpatialTracker & 36.2 & 43.6 & 89.5 & 9 mins \\
E2Vid + SceneTracker   & --   & 55.4 & --   & 5 mins \\
E2Vid + DELTA          & 76.1 & 81.7 & 89.9 & 0.5 mins \\

E2Vid + CoTracker3 & {76.7} & {83.5} & {90.2} & {--} \\
E2Vid + DELTAv2 & 78.4 & {86.7} & {92.4} & {0.35} \\

\midrule
E-DELTA                & 79.7 & 85.1 & 94.5 & 0.5 mins \\
Ours                   & \textbf{83.5} & \textbf{88.6} & \textbf{96.5} & \textbf{0.213 mins} \\
\bottomrule
\end{tabular}
}
\end{table}

\begin{table*}[!ht]
\centering
\caption{We evaluate 3D point tracking performance on TAPVid3D dataset. For a fair comparison, we reran SpatialTracker, SceneTracker, Co-Tracker and DELTA with their released code and E2VID, applying the same inference protocol used for our model.}
\label{tab:tapvid3d_results}
\resizebox{\linewidth}{!}{
\begin{tabular}{l|ccc|ccc|ccc|ccc}
\toprule
\multirow{2}{*}{\textbf{Methods}} 
& \multicolumn{3}{c|}{\textbf{Aria}} 
& \multicolumn{3}{c|}{\textbf{DriveTrack}} 
& \multicolumn{3}{c|}{\textbf{PStudio}} 
& \multicolumn{3}{c}{\textbf{Average}} \\
\cmidrule(lr){2-4}
\cmidrule(lr){5-7}
\cmidrule(lr){8-10}
\cmidrule(lr){11-13}
& AJ$\uparrow$ & APD$_{3D}\uparrow$ & OA$\uparrow$
& AJ$\uparrow$ & APD$_{3D}\uparrow$ & OA$\uparrow$
& AJ$\uparrow$ & APD$_{3D}\uparrow$ & OA$\uparrow$
& AJ$\uparrow$ & APD$_{3D}\uparrow$ & OA$\uparrow$ \\
\midrule
E2Vid + CoTracker
& 11.8 & 20.1 & 82.1
& 12.7 & 20.0 & 78.8
& 6.4 & 11.2 & 65.5
& 8.7 & 16.6 & 75.7 \\

E2Vid + SpatialTracker
& 11.2 & 18.5 & 88.6
& 7.5 & 13.2 & 80.0
& 5.5 & 12.3 & 78.5
& 9.3 & 11.8 & 81.6 \\

E2Vid + SceneTracker
& - & 21.1 & -
& - & 5.9 & -
& - & 11.9 & -
& - & 15.0 & - \\

E2Vid + DELTA
& 14.5 & 22.1 & 83.5
& 13.2 & 20.0 & 81.0
& 6.8 & 13.0 & 71.0
& 11.7 & 17.4 & 82.5 \\

\midrule
E-DELTA
& 13.3 & 21.3 & 82.0
& 14.0 & 18.5 & 81.0 
& 6.1 & 12.3 & 73.5
& 11.5 & \textbf{18.4} & 81.0 \\
Ours
& \textbf{14.8} & \textbf{23.5} & \textbf{85.1}
& \textbf{15.9} & \textbf{19.7} & \textbf{86.0}
& \textbf{7.2} & \textbf{14.3} & \textbf{76.4}
& \textbf{13.0} & 18.0 & \textbf{84.3} \\
\bottomrule
\end{tabular}
}
\end{table*}

\subsection{Datasets}
We evaluate our approach across multiple tracking scenarios, including 2D point tracking, 3D point tracking, and dense 3D tracking. 
To support training, we construct a synthetic event-based dataset EventKubric3D, through a multi-stage generation pipeline. 
We first render dynamic RGB-D scenes in Kubric \cite{kubric}, consisting of falling rigid objects with diverse backgrounds, then temporally upsample the rendered sequences using FILM \cite{film}, and finally synthesize event streams from the high-frame-rate videos using ESIM \cite{esim}. 
The resulting dataset contains 5,632 training sequences and 143 test sequences, with dense trajectory annotations for pixels sampled from the first, middle, and final frames. 
For evaluation, we use TAPVid2D \cite{tapvid}, CVO \cite{cvo1} for 2D point tracking, TAPVid3D \cite{tapvid3d} and LSFOdyssey \cite{odyssey} for 3D tracking, and EventKubric3D for dense 3D tracking. 
For TAPVid2D \cite{tapvid}, TAPVid3D \cite{tapip3d}, and LSFOdyssey \cite{odyssey}, we generate event streams by applying FILM-based \cite{film} temporal upsampling followed by ESIM-based (E2VID) \cite{esim} event simulation.
{We also use EVIMO2 \cite{burner2022evimo2}, which is a real event-camera benchmark with independently moving objects and motion-capture ground truth.}
All evaluations use a single model trained only on the EventKubric3D training split, with no per-dataset fine-tuning.
Apart from the EventKubric3D test set, every benchmark therefore measures zero-shot cross-dataset generalization.
Further details about the implementation and training scheme are in the supplementary material.

\subsection{Metrics}
For dense 3D tracking and point tracking, we report the average percent of points within a distance threshold (APD$_{3D}$), the fraction of tracked points whose 3D localization error falls below a given threshold, averaged over multiple thresholds.
We further report occlusion accuracy (OA) for visibility prediction, and average Jaccard (AJ) as a joint measure of spatial tracking accuracy and occlusion consistency.

\begin{figure}[!ht]
    \centering
    \includegraphics[width=\linewidth]{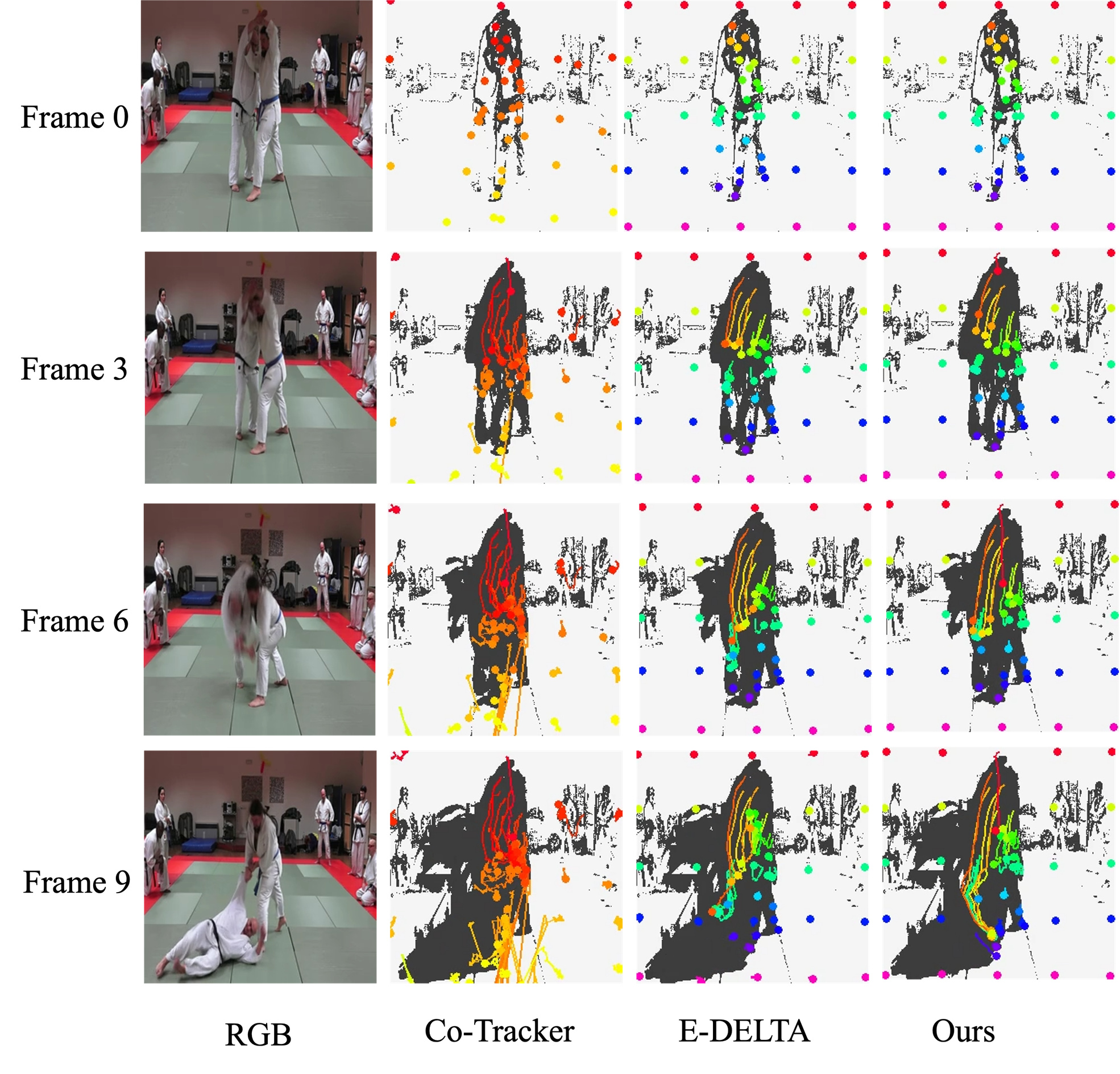}
    \caption{2D Tracking Visualization from TAPVID2D dataset.}
    \label{fig:2d_vis}
\end{figure}

\subsection{Comparison to prior works}

\noindent \textbf{Baselines.}
Our main baseline is an event-adapted version of DELTA \cite{delta} (E-DELTA), where the original image encoder is replaced with an event encoder while the rest of the tracking pipeline is kept unchanged. 
We further compare against SpatialTracker \cite{spatialtracker}, SceneTracker\cite{scenetracker}, CoTracker \cite{cotracker}, CoTracker3 \cite{karaev2025cotracker3}, and DELTAv2 \cite{ngo2025deltav2} by running these methods on E2VID-reconstructed images from the event stream. 
This allows a broad range of techniques (including 2D and 3D trackers, using RGB or event inputs) to be evaluated from a common basis. 
For a fair comparison, all 3D methods receive identical depth maps for each benchmark.
For SceneTracker \cite{scenetracker}, we report only APD$_{3D}$ since occlusion predictions are unavailable.

\noindent\textbf{2D sparse point tracking results.}
For sparse tracking ($<10$K points), our model switches to a sparse mode by modifying only the spatial state-space mixer. On TAPVid \cite{tapvid}, our method consistently outperforms SpatialTracker \cite{spatialtracker}, SceneTracker \cite{scenetracker}, and DELTA \cite{delta} with E2VID \cite{esim} across DAVIS, RGB-Stacking, and Kinetics (Table~\ref{tab:tapvid_2d}).
Qualitative results are shown in Fig.~\ref{fig:2d_vis}. 
Compared with DELTA + E2VID, E-DELTA benefits from native events on Kinetics and DAVIS, while our full model also closes the gap on RGB-Stacking, reaching $76.2$ vs.\ $71.3$ AJ.

{We further evaluate zero-shot generalization on the real-event EVIMO2 dataset \cite{burner2022evimo2}. 
Our model achieves 70.2 AJ, 80.1 $\delta^{x}_{\mathrm{avg}}$, and 92.5 OA, outperforming ETAP by 4.1, 1.2, and 3.0 points, respectively. 
It also surpasses RGB-based and E2VID reconstruction baselines, highlighting the benefit of native event representations, particularly for fast motion where RGB frames are more susceptible to motion blur and limited temporal resolution.}

\begin{figure*}[!ht]
    \centering
    \includegraphics[width=0.88\linewidth]{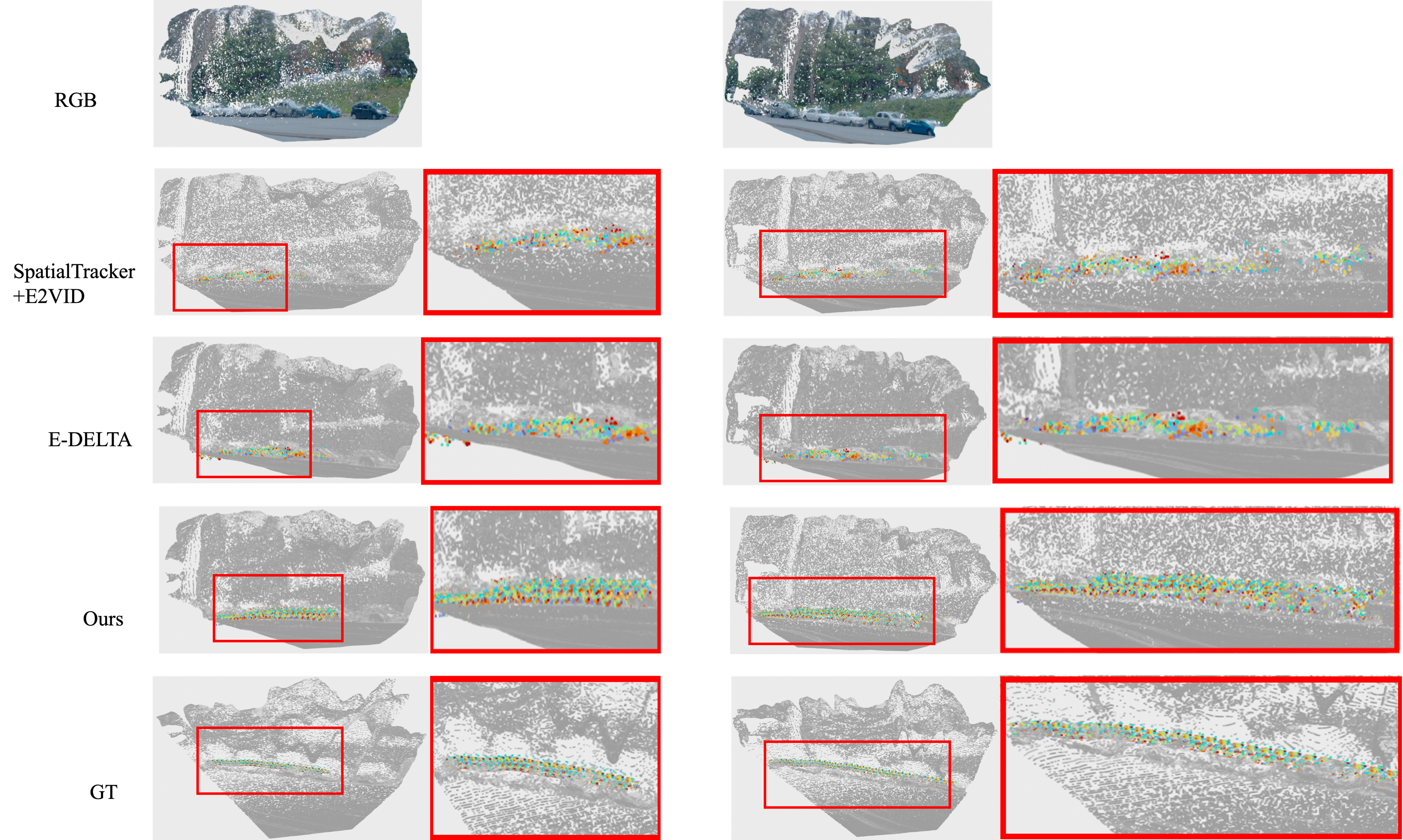}
    \caption{Dense 3D tracking visualization.}
    \label{fig:dense3d_vis}
\end{figure*}

\noindent \textbf{Dense 3D tracking results.}
We evaluate dense 3D tracking on the synthetic EventKubric3D test set, where our method achieves strong gains over competing approaches in tracking accuracy (see Table \ref{tab:kubric3d}).
Qualitative examples are shown in Fig.~\ref{fig:dense3d_vis}.
Compared with SceneTracker \cite{scenetracker}, SpatialTracker \cite{spatialtracker}, CoTracker3 \cite{karaev2025cotracker3}, and DELTAv2 \cite{ngo2025deltav2}, our model more reliably localizes moving objects and maintains their structural consistency across frames.
As in the 2D setting, the comparison between E-DELTA and E2VID+DELTA confirms that native event input helps, improving all three metrics ($+3.6$ AJ, $+3.4$ APD3D, $+4.6$ OA).
Reconstruction-based frame trackers remain limited for dense 3D tracking. 
E2VID + SpatialTracker achieves only $36.2$ AJ and $43.6$ APD${3D}$, while stronger dense trackers such as DELTA, CoTracker3, and DELTAv2 improve to $76.1$, $76.7$, and $78.4$ AJ, respectively. In contrast, our event-native model reaches $83.5$ AJ and $88.6$ APD${3D}$, showing the advantage of directly exploiting event data for dense 3D point tracking.


\noindent \textbf{3D sparse point tracking results.}
We further test generalization on TAPVid3D \cite{tapip3d} using depth maps from UniDepth \cite{unidepth}. 
The results in Table \ref{tab:tapvid3d_results} show that our method consistently outperforms SpatialTracker, SceneTracker, and 3D-lifted 2D trackers across most subsets and overall averages. Moreover, our method achieves these gains with substantially lower runtime (0.213 mins vs 0.5 mins), demonstrating its efficiency for dense 3D tracking.

Additional quantitative results on LSFOdyssey \cite{odyssey} and CVO \cite{cvo1}, together with qualitative results on real event-camera data from DSEC \cite{gehrig2021dsec} and EDS \cite{hidalgo2022eds}, are provided in the supplementary material.


\begin{table}[!ht] 
\centering 
\small
\caption{Ablation study on spatial traversal order.} 
\label{tab:ablation_scan_order} 
\begin{tabular}{lccc} 
\toprule 
\multirow{2}{*}{\textbf{Traversal Order}} & \multicolumn{3}{c}{\textbf{EventKubric3D}} \\ 
\cmidrule(lr){2-4} & AJ$\uparrow$ & APD$_{3D}\uparrow$ & OA$\uparrow$ \\ \midrule 
Row scan & 68.5 & 72.0 & 84.1 \\ 
Column scan & 66.2 & 71.7 & 83.3 \\ 
Row-Column scan & 78.4 & 80.7 &  89.1\\ 
Hilbert scan & 80.5 & 84.4 & 94.0 \\ 
Hybrid scan & \textbf{83.5} & \textbf{88.6} & \textbf{96.5} \\ 
\bottomrule 
\end{tabular} 
\end{table}
\begin{table}[!ht] 
\centering 
\small
\caption{Ablation study on the global sequence modeling module.} 
\label{tab:ablation_sequence_module} \begin{tabular}{lccc} 
\toprule 
\multirow{2}{*}{\textbf{Module}} & \multicolumn{3}{c}{\textbf{EventKubric3D}} \\ \cmidrule(lr){2-4} & AJ$\uparrow$ & APD$_{3D}\uparrow$ & OA$\uparrow$ \\ \midrule 
Conv1D & 67.0 & 75.1 & 85.7 \\
RNN & 71.4 & 75.0 & 92.0 \\  
Self-Attention & 78.7 & 80.0 & 92.3 \\  
Mamba (w/ hybrid scanning) & \textbf{83.5} & \textbf{88.6} & \textbf{96.5} \\ \bottomrule 
\end{tabular}
\end{table}

\subsection{Ablation Study}
We conduct ablation studies to analyze the design choices in the proposed EDMTracker, including the spatial scanning strategy of the global state-space mixing, the choice of sequence modeling module in the global mixer. 
All ablation models are trained and tested on the EventKubric3D dataset.

We first investigate the effect of spatial traversal order on global information exchange. 
Since the scan pattern defines how points are sequentially arranged, it directly influences how local neighborhoods and distant regions communicate within the global mixer. 
We compare several traversal strategies, including row-wise scanning, column-wise scanning, row-column scanning, Hilbert curve scanning \cite{hilbert}, and a hybrid strategy that combines row-column and Hilbert scanning. 
As shown in Table \ref{tab:ablation_scan_order}, the hybrid traversal consistently achieves the best performance, indicating that combining structured grid-wise ordering with locality-preserving Hilbert ordering leads to more effective spatial propagation.


We further ablate the sequence modeling module in the global mixer by replacing Mamba with RNN, self-attention, and Conv1D while keeping the rest of the architecture unchanged. 
As shown in Table \ref{tab:ablation_sequence_module}, Mamba consistently achieves the best performance, demonstrating its effectiveness in modeling long-range spatial dependencies and enabling efficient global information propagation.

Additional ablations on architectural design choices, depth-source selection, and zero-shot generalization are provided in the supplementary material.


\section{Conclusion}
\label{sec:conclusion}
We presented EDMTracker, an event-based framework for dense 3D tracking of arbitrary points, and, to our knowledge, the first method to perform dense 3D point tracking directly from event streams.
The method replaces costly attention-based spatial communication with global state-space mixing over a shared track
grid, enabling efficient information propagation across sparse, dense, and virtual tokens. 
By combining temporal state-space modeling with hybrid spatial scanning, EDMTracker supports both local motion consistency and long-range interaction, which is important for motion-dependent event observations.
Across 2D, 3D, and dense 3D tracking benchmarks, EDMTracker produces dense 2D/3D trajectories from event streams and outperforms both reconstruction-based and event baselines.
These results suggest that state-space mixing is a promising alternative to spatial attention for dense event-based 3D tracking, particularly when tracking many points over long temporal windows.

\section*{Acknowledgement}
This work was supported by the Engineering and Physical Sciences Research Council (EPSRC), part of UK Research and Innovation (UKRI), under grant reference UKRI560.

{
    \small
    \bibliographystyle{ieeenat_fullname}
    \bibliography{main}
}
\clearpage
\setcounter{figure}{0}
\setcounter{table}{0}
\appendix
\twocolumn[
    \begin{center}
    {\Large \textbf{EDMTracker: Event-based Dense 3D Tracking of Any Point with Global State-space Mixing}\par}
    \vspace{2em}
    {\large \textbf{Supplementary Material}\par}
    \end{center}
    \vspace{1em}
]

\section{Method Detail}
\subsection{Event stack description}
For the event-frame input, we adopt a mixed-density stacking strategy \cite{nam2022stereo}. Given a target timestep $\tau_t$, we collect the $N_e$ events that occur immediately before it, defined as
\[
E_t = \{ e_i \mid t_i \leq \tau_t \}.
\]
These events are converted into a multi-channel representation $I_t$ with $C=10$ channels, denoted by $\{h_c\}_{c=1}^{C}$. Each channel $h_c \in \mathbb{R}^{H \times W}$ is a spatial event histogram constructed using bilinear splatting. The channels are formed hierarchically: the first channel uses all $N_e$ events, while each subsequent channel uses a progressively smaller subset of the most recent events,
\[
n_c = \left\lfloor \frac{N_e}{2^{c-1}} \right\rfloor .
\]
Thus, $h_1$ captures the full event history before $\tau_t$, whereas higher-index channels focus on increasingly recent events. This representation preserves both long-term motion context and fine temporal information close to the queried timestep.

\begin{table}[!ht]
\centering
\caption{Representation, encoder, and tokenization hyperparameters.}
\label{tab:implementation_hyperparams}
\begin{tabular}{lc}
\toprule
\textbf{Parameter} & \textbf{Value} \\
\midrule
Event density layers ($B$)        & 5 \\
Input resolution                  & $384 \times 512$ \\
Concentration network channels    & 32 \\
Feature dimension                 & 128 \\
Token dimension                   & 1032 \\
Training / inference iterations   & 4 / 6 \\
Temporal window length            & 16 \\
Number of virtual tracks          & 64 \\
\bottomrule
\end{tabular}
\end{table}

\section{Experimental Details}

\subsection{Training Loss}

We apply supervision to both the coarse low-resolution predictions and the final upsampled outputs. The training objective combines image-plane tracking, inverse-depth estimation, and visibility prediction losses:
\begin{equation}
\mathcal{L}
=
\lambda_{2D}\mathcal{L}_{2D}
+
\lambda_{\mathrm{depth}}\mathcal{L}_{\mathrm{depth}}
+
\lambda_{\mathrm{vis}}\mathcal{L}_{\mathrm{vis}},
\end{equation}
where, $\mathcal{L}_{2D}$ and $\mathcal{L}_{\mathrm{depth}}$ are L1 losses computed between the predictions and ground truth for 2D coordinates and inverse depth, respectively. The visibility loss $\mathcal{L}_{\mathrm{vis}}$ is optimized using binary cross-entropy. We set the loss weights empirically to $\lambda_{2D}=100.0$, $\lambda_{\mathrm{depth}}=1.0$, and $\lambda_{\mathrm{vis}}=0.1$.

\subsection{Implementation details}
We employ Concentration Net as the event feature extractor. 
It follows a U-Net-style architecture and uses an attention mechanism to emphasize informative regions from the mixed-density event stacks $E_{1,\ldots,M}$. 
Unlike existing methods, which extracts a single-scale feature map and later applies pooling inside the correlation module, our extractor directly produces a multi-scale feature pyramid at $2\times$, $4\times$, and $8\times$ downsampling levels.
Dense pixel tracking is performed at a resolution of $H/4 \times W/4$, corresponding to a downsampling factor of $r=4$. 
The state-space tracking module consists of 8 spatial-temporal Mamba blocks, and the iterative update process is run for 6 steps. 
During training, we use $12 \times 16$ anchor tracks, and the shared spatial grid is also set to $12 \times 16$.

\subsection{Training details}

We train the model in two stages. In the first stage, we pretrain using only the 2D tracking and visibility objectives for 100K iterations. 
We then continue training for another 100K iterations with the full objective. All experiments are performed on 4 RTX PRO 6000 GPUs using bfloat16 (BF16) precision for both training and evaluation.
We use the AdamW optimizer with a per-GPU batch size of 2. 
The learning rate is initialized to $10^{-4}$ and follows a linear one-cycle schedule.
Moreover, to reduce memory usage during training, we supervise a randomly sampled patch of size $N' = 30 \times 40$ from the dense 3D trajectory map instead of using the full map. 
Input videos are resized to $384 \times 512$ for both training and evaluation.

\begin{table*}[!ht]
\centering
\caption{Comparison on CVO benchmark. EPE is reported for all points (occluded and visible).}
\label{tab:cvo_results}
\small
\setlength{\tabcolsep}{4pt}

\begin{tabular}{lcc|cc}
\toprule
\multirow{2}{*}{\textbf{Methods}} 
& \multicolumn{2}{c|}{\textbf{CVO-Clean} (7 frames)}
& \multicolumn{2}{c}{\textbf{CVO-Final} (7 frames)} \\
\cmidrule(lr){2-3} \cmidrule(lr){4-5}
& EPE$\downarrow$ \textit{(all)} & IoU$\uparrow$
& EPE$\downarrow$ \textit{(all)} & IoU$\uparrow$ \\
\midrule

CoTracker + E2VID  
& 2.3 & 73.6 
& 1.8 & 71.1 \\

SpatialTracker + E2VID 
& 1.9  & 65.5 
& 1.8  & 64.1 \\

DELTA + E2VID
& 1.5  & 76.0 
& 1.1  & 75.8 \\

\midrule

E-DELTA
& 0.95  & 76.3 
& 0.97 & 74.7 \\

Ours 
& \textbf{0.87}  & \textbf{79.7} 
& \textbf{0.94}  & \textbf{78.3} \\
\bottomrule
\end{tabular}

\end{table*}

\begin{table}[!ht]
\centering
\small
\caption{3D tracking results on the LSFOdyssey dataset.}
\label{tab:lsf}
\begin{tabular}{lccc}
\toprule
\multirow{2}{*}{\textbf{Methods}} 
& \multicolumn{3}{c}{\textbf{LSFOdyssey}} \\
\cmidrule(lr){2-4}
& AJ$\uparrow$ 
& APD$_{3D}$ $\uparrow$ 
& OA$\uparrow$ \\
\midrule
E2Vid + SpatialTracker & 7.8 & 9.1 & 83.2 \\
E2Vid + SceneTracker   & - & 55.3 & - \\
E2Vid + DELTA          & 26.5 & 32.7 & 81.1 \\
\midrule
E-DELTA               & 27.1 & 34.2 & 83.5 \\
Ours                  & \textbf{30.3} & \textbf{35.7} & \textbf{86.8} \\
\bottomrule
\end{tabular}
\end{table}

\section{Additional results}

\subsection{Additional Sparse 3D trackig result}
We also evaluate on LSFOdyssey (see Table \ref{tab:lsf}) using the same model trained only on EventKubric3D. The results show that our method generalizes well to this benchmark without additional domain-specific fine-tuning.
Despite this domain gap and the absence of fine-tuning, our model still leads every baseline on all three metrics ($30.3$ AJ, $+3.8$ over E2VID+DELTA). 
As in the dense 3D setting, the reconstruction-based SpatialTracker collapses ($7.8$ AJ vs.\ DELTA's $26.5$), confirming that sparse frame trackers do not transfer effectively to 3D tracking from E2VID reconstructions.

\subsection{Long-range 2D flow esimaton}

We additionally evaluate our method against baseline models on dense 2D tracking on CVO dataset \cite{cvo1, cvo2}.
This setting removes the influence of 3D cues and supervision, allowing a direct assessment of theproposed architecture for dense per-pixel correspondence estimation.
As shown in Table~\ref{tab:cvo_results}, our method achieves the best performance on both CVO-Clean and CVO-Final, with the lowest EPE and highest IoU among all methods. Compared with E-DELTA, our model further improves dense 2D tracking accuracy, demonstrating stronger correspondence estimation from event inputs.
Our method achieves the best overall performance on both CVO-Clean and CVO-Final. On CVO-Clean, it obtains an EPE of $0.87$ and IoU of $79.7$, improving over E-DELTA by $0.08$ EPE and $3.4$ IoU points. On CVO-Final, our method also performs best, reaching $0.94$ EPE and $78.3$ IoU, compared to $0.97$ EPE and $74.7$ IoU for E-DELTA. These results show that our event-native tracker provides more accurate dense correspondences than both E2VID-based pipelines and the event-based baseline.

\begin{table}[!ht] 
\centering 
\caption{Ablation study on virtual tracks.} 
\label{tab:supp_abl_virtual} 
\begin{tabular}{lccc} 
\toprule \multirow{2}{*}{\textbf{Model}} & \multicolumn{3}{c}{\textbf{EventKubric3D}} \\ 
\cmidrule(lr){2-4} & AJ$\uparrow$ & APD$_{3D}\uparrow$ & OA$\uparrow$ \\ \midrule 
w/o vitual tracks & 78.5 & 80.0 & 89.3 \\ 

w/ virtual tracks (Ours) & \textbf{83.5} & \textbf{88.6} & \textbf{96.5} \\ 
\bottomrule 
\end{tabular} 
\end{table}

\subsection{Ablation on virtual tracks}

We additionally ablate the contribution of virtual tracks on EventKubric3D, as shown in Table~\ref{tab:supp_abl_virtual}. 
Removing virtual tracks leads to a clear performance drop, reducing AJ from $83.5$ to $78.5$, APD$_{3D}$ from $88.6$ to $80.0$, and OA from $96.5$ to $89.3$. 
This shows that virtual tracks provide useful global context and improve both 3D localization and occlusion reasoning.

\begin{table}[!ht] 
\centering 
\caption{Ablation study on the temporal sequence modeling module.} 
\label{tab:ablation_sequence_module} \begin{tabular}{lccc} 
\toprule 
\multirow{2}{*}{\textbf{Module}} & \multicolumn{3}{c}{\textbf{EventKubric3D}} \\ \cmidrule(lr){2-4} & AJ$\uparrow$ & APD$_{3D}\uparrow$ & OA$\uparrow$ \\ \midrule 
Conv1D & 45.0 & 48.2 & 68.5 \\
RNN & 67.3 & 77.8 & 88.4 \\  
Self-Attention & 75.7 & 84.1 & 90.0 \\  
Mamba (w/ hybrid scanning) & \textbf{83.5} & \textbf{88.6} & \textbf{96.5} \\ \bottomrule 
\end{tabular}
\end{table}

\subsection{Ablation on temporal modules}
Table \ref{tab:ablation_sequence_module} compares different temporal modeling modules. Conv1D and RNN perform substantially worse, indicating that local or recurrent temporal aggregation is insufficient for long-range 3D tracking. Self-attention improves performance to 75.7 AJ and 84.1 APD${3D}$, while Mamba with hybrid scanning achieves the best results at 83.5 AJ, 88.6 APD${3D}$, and 96.5 OA. This corresponds to gains of 7.8 AJ, 4.5 APD$_{3D}$, and 6.5 OA over self-attention, highlighting the effectiveness of state-space modeling for long-range temporal reasoning.

\begin{table}[!ht] 
\centering 
\caption{Ablation study on the coordinate projection of the grid.} 
\label{tab:ablation_co_po} \begin{tabular}{lccc} 
\toprule 
\multirow{2}{*}{\textbf{Module}} & \multicolumn{3}{c}{\textbf{EventKubric3D}} \\ \cmidrule(lr){2-4} & AJ$\uparrow$ & APD$_{3D}\uparrow$ & OA$\uparrow$ \\ \midrule 
Addition & 58.5 & 67.1 & 76.0 \\
Multiplication & 55.8 & 63.1 & 68.5 \\  
Concatenation & 76.4 & 81.3 & 85.3 \\  
Ours (shared projection) & \textbf{83.5} & \textbf{88.6} & \textbf{96.5} \\ \bottomrule 
\end{tabular}
\end{table}

\subsection{Ablation on coordinate projection.}
Table \ref{tab:ablation_co_po} evaluates different strategies for combining features in the projected grid. Simple addition and multiplication perform poorly, while concatenation improves performance substantially. Our shared coordinate projection achieves the best results, reaching 83.5 AJ, 88.6 APD$_{3D}$, and 96.5 OA. This indicates that explicitly projecting heterogeneous track features into a common coordinate-aware representation is more effective than direct feature fusion.

\begin{table}[!ht] 
\centering 
\caption{Ablation study on coarse-to-fine design.} 
\label{tab:ablation_c_f} \begin{tabular}{lccc} 
\toprule 
\multirow{2}{*}{\textbf{Module}} & \multicolumn{3}{c}{\textbf{EventKubric3D}} \\ \cmidrule(lr){2-4} & AJ$\uparrow$ & APD$_{3D}\uparrow$ & OA$\uparrow$ \\ \midrule 
KNN & 40.5 & 48.4 & 55.0 \\
Biliner interpolation & 48.7 & 56.1 & 59.9 \\  
Bicubic interpolation & 51.7 & 60.0 & 68.8 \\  
Ours (coarse-to-fine) & \textbf{83.5} & \textbf{88.6} & \textbf{96.5} \\ \bottomrule 
\end{tabular}
\end{table}
\subsection{Ablation on Coarse-to-fine design.}
Table \ref{tab:ablation_c_f} compares different strategies for recovering dense predictions from coarse tracks. KNN and standard bilinear/bicubic interpolation yield considerably lower performance, whereas our learned coarse-to-fine refinement achieves 83.5 AJ, 88.6 APD$_{3D}$, and 96.5 OA. This shows that simple interpolation is insufficient for accurate dense 3D trajectories, and that learned refinement is critical for preserving fine-grained motion and geometry.

\begin{table}[!ht]
\centering
\caption{Depth Source Ablation for EDMTracker 3D point tracking on EventKubric3D dataset.}
\label{tab:depth_ablation_eventkubric}
\begin{tabular}{lccc}
\toprule
\multirow{2}{*}{\textbf{Depth Source}} &
\multicolumn{3}{c}{\textbf{EventKubric3D}} \\
\cmidrule(lr){2-4}
& AJ$\uparrow$ & APD$_{3D}\uparrow$ & OA$\uparrow$ \\
\midrule
E2VID + UniDepth     & 79.1 & 85.1 & 93.0 \\
Event + Depth AnyEvent       & 83.2 & 87.6 & 95.1 \\
EventKubric GT depth       & \textbf{83.5} & \textbf{88.6} & \textbf{96.5} \\
\bottomrule
\end{tabular}
\end{table}
\subsection{Ablation on Depth Source}
Table~\ref{tab:depth_ablation_eventkubric} compares different depth sources for EDMTracker on EventKubric3D dataset. 
Depth AnyEvent \cite{bartolomei2025depthanyevent} outperforms depth estimated from E2VID reconstructions, improving AJ from 79.1 to 83.2 and APD${3D}$ from 85.1 to 87.6. 
Event-only Depth AnyEvent performs close to EventKubric GT depth, with only a small gap of 0.3 AJ, 1.0 APD${3D}$, and 1.4 OA, which indicates that EDMTracker can retain strong 3D tracking performance without relying on RGB frames.

\begin{table}[!ht] 
\centering 
\caption{Ablation study on training supervision.} 
\label{tab:ablation_supervision} 
\begin{tabular}{lccc} 
\toprule \multirow{2}{*}{\textbf{Training Strategy}} & \multicolumn{3}{c}{\textbf{EventKubric3D}} \\ 
\cmidrule(lr){2-4} & AJ$\uparrow$ & APD$_{3D}\uparrow$ & OA$\uparrow$ \\ \midrule 
Sparse-only training & 34.2 & 42.5 & 70.0 \\ 
Dense-only training & 80.0 & 85.5 & 95.0 \\ 
Joint training & \textbf{83.5} & \textbf{88.6} & \textbf{96.5} \\ 
\bottomrule 
\end{tabular} 
\end{table}
\subsection{Ablation on training strategy}
We also study the impact of different supervision strategies. 
Sparse-only training provides strong trajectory supervision for queried points but offers limited constraints for dense predictions, while dense-only training improves spatial consistency but is less effective for arbitrary point queries. 
Joint training combines both objectives and, as shown in Table \ref{tab:ablation_supervision}, yields the most balanced performance across sparse tracking, dense flow, and dense 3D tracking.

\begin{figure*}[!ht]
    \centering
    \includegraphics[width=0.9\linewidth]{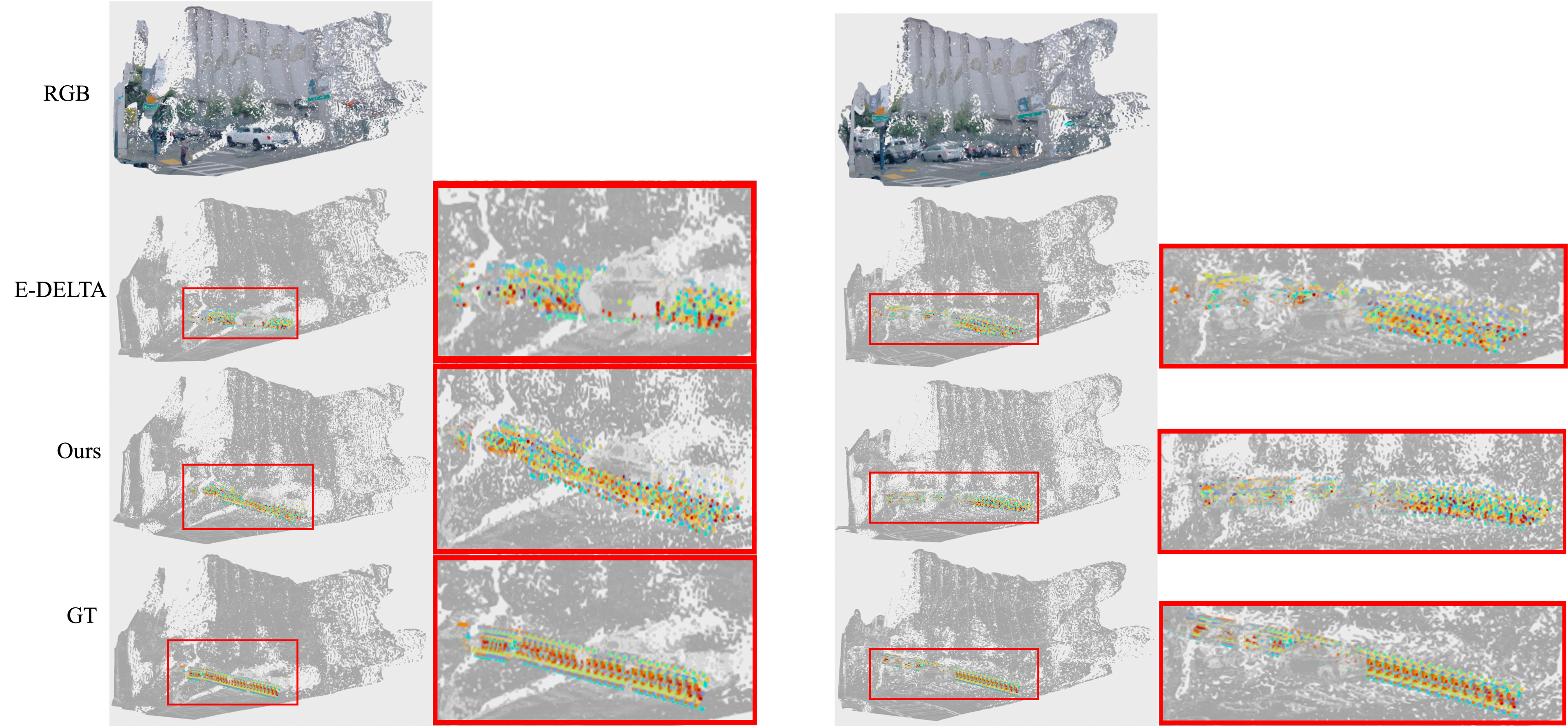}
    \caption{Dense 3D tracking visualization on TAPVid3D.}
    \label{fig:suppl_dense3d_vis}
\end{figure*}

\begin{figure*}[!ht]
    \centering
    \includegraphics[width=0.85\linewidth]{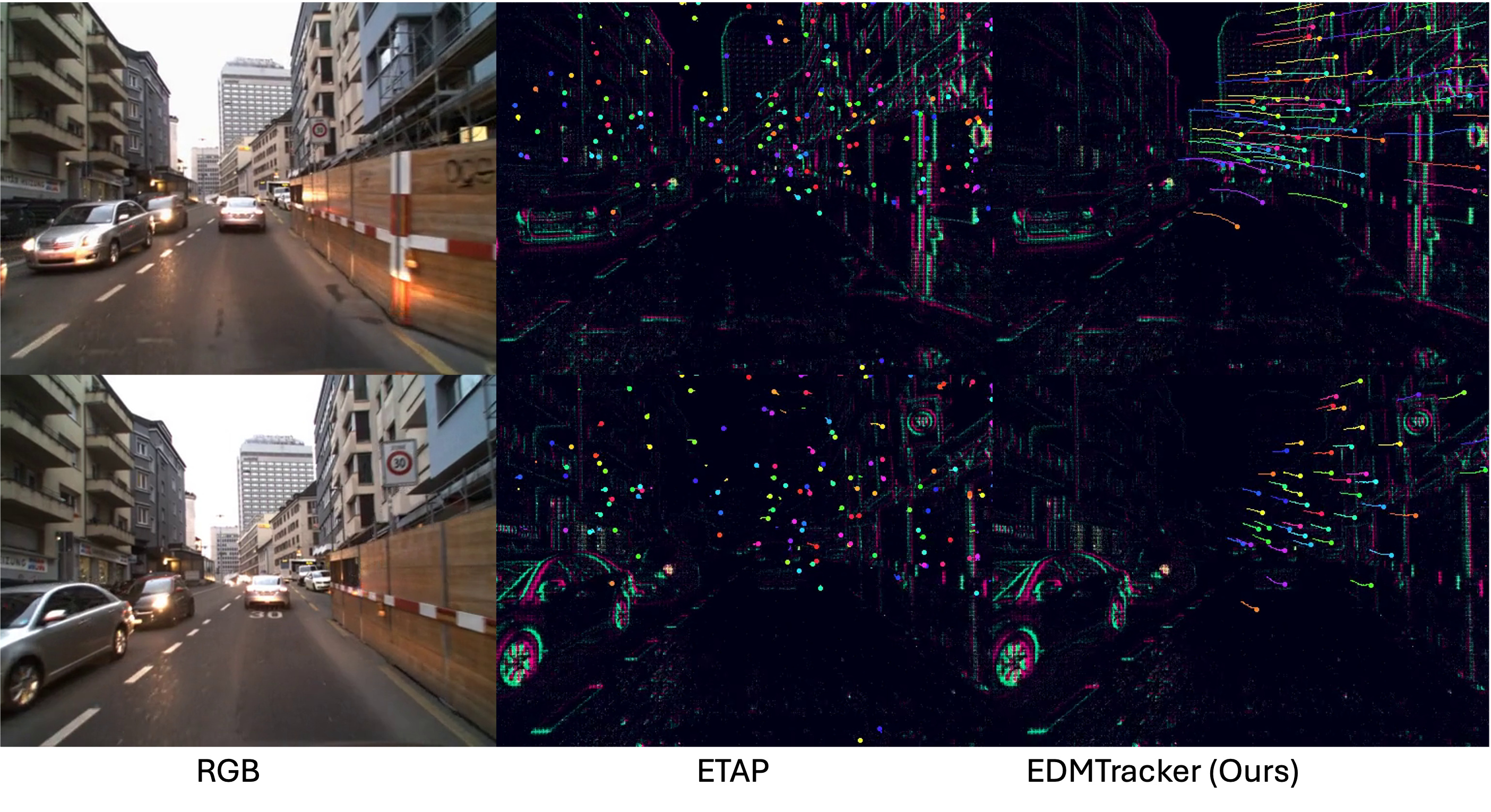}
    \caption{Qualitative tracking results on DSEC real event driving data ($zurich\_city\_00\_b$). Each row shows the reference RGB frame (left), ETAP (middle), and EDMTracker (right) on identical event input and queries.}
    \label{fig:suppl_dsec_vis}
\end{figure*}

\begin{figure*}[!ht]
    \centering
    \includegraphics[width=0.85\linewidth]{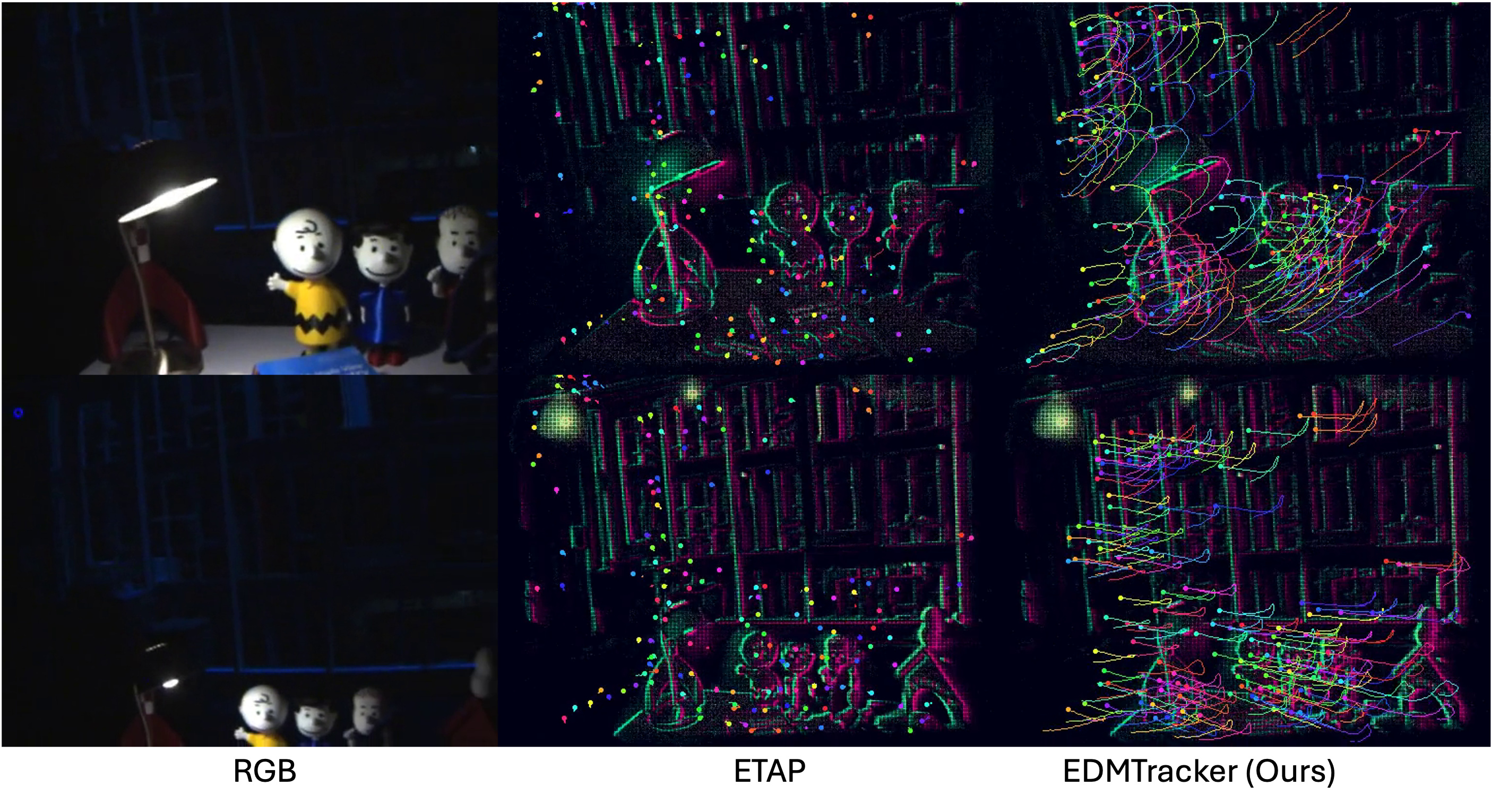}
    \caption{Qualitative tracking results on EDS real event data ($00\_peanuts\_dark$). Each row shows the reference RGB frame (left), ETAP (middle), and EDMTracker (right) on identical event input and queries.}
    \label{fig:suppl_eds_vis}
\end{figure*}

\section{Additional visual results}
We provide additional qualitative results to further demonstrate the dense 3D tracking capability of our method (see Fig. \ref{fig:suppl_dense3d_vis}. 
Across different scenes and motion patterns, our model produces temporally consistent 3D trajectories and preserves object structures over long sequences. 
The results show that the predicted tracks remain coherent even under large motion, partial occlusion, and sparse event observations. 
Compared with baseline methods, our approach better maintains dense point correspondences on moving objects and reduces trajectory drift over time. 
RGB frames are shown only for visualization, while the tracking predictions are generated from event inputs.

Figures \ref{fig:suppl_dsec_vis} and \ref{fig:suppl_eds_vis} show qualitative tracking results on two real event datasets unseen during training.
DSEC \cite{gehrig2021dsec} driving sequence ($zurich\_city\_00\_b$) contains strong forward ego-motion, and the EDS \cite{hidalgo2022eds} sequence $00\_peanuts\_dark$, captured by a moving camera in low light. 
In both cases, query points are seeded automatically on event activity and tracked through 10 ms mixed-density event frames over a 3s window. 
Despite being trained exclusively on synthetic data, EDMTracker produces dense, temporally coherent trajectories.
On DSEC, tracks stream toward the image periphery in a pattern consistent with the vehicle's forward motion, and on EDS the recovered flow field bends smoothly with the camera trajectory, even in regions where the low-light RGB reference contains little visible structure. 

\begin{table*}[!ht]
  \centering\setlength{\tabcolsep}{6pt}
  \caption{Ablations, in domain and zero-shot. Each row changes one
  design choice from the full model in the first row. 
  In addition to the in-domain test set, every ablation is evaluated zero-shot on TAPVid3D with simulated events, which shows whether the components that help in domain are also the ones driving cross-dataset generalization.}
  \begin{tabular}{lcccccc}
    \toprule
    & \multicolumn{3}{c}{EventKubric3D (in-domain)} & \multicolumn{3}{c}{TAPVid3D (zero-shot)} \\
    \cmidrule(lr){2-4}\cmidrule(lr){5-7}
    Configuration & AJ$\uparrow$ & APD$_{3D}\uparrow$ & OA$\uparrow$ & AJ$\uparrow$ & APD$_{3D}\uparrow$ & OA$\uparrow$ \\
    \midrule
    \textbf{Full model} & \textbf{83.5} & \textbf{88.6} & \textbf{96.5} & \textbf{13.0} & \textbf{18.0} & \textbf{84.3} \\
    \midrule
    \multicolumn{7}{l}{\textit{Architecture components}} \\
    temporal SSM $\rightarrow$ attention & 75.7 & 84.1 & 90.0 & 11.8 & 15.4 & 71.4 \\
    w/o coordinate projection (concatenation) & 76.4 & 81.3 & 85.3 & 10.5 & 13.8 & 66.3 \\
    w/o virtual tokens & 78.5 & 80.0 & 89.3 & 7.5 & 10.1 & 61.5 \\
    \midrule
    \multicolumn{7}{l}{\textit{Supervision}} \\
    sparse only & 34.2 & 42.5 & 70.0 & 7.1 & 9.8 & 60.0 \\
    dense only & 80.0 & 85.5 & 95.0 & 11.5 & 14.8 &  78.7 \\
    \bottomrule
  \end{tabular}
  \label{tab:abl_zero_shot}
\end{table*}

\section {Zero-shot component analysis} 
Table \ref{tab:abl_zero_shot} shows that the architectural choices that improve in-domain performance also contribute directly to cross-dataset generalization. 
On TAPVid3D \cite{tapvid3d}, the full model achieves 13.0 AJ, 18.0 APD${3D}$, and 84.3 OA. 
Replacing the temporal SSM with attention reduces performance to 11.8/15.4/71.4, while removing the coordinate projection further lowers it to 10.5/13.8/66.3. 
The largest architectural degradation occurs without virtual tokens, where AJ drops to 7.5 and APD${3D}$ to 10.1, indicating that global context is particularly important for zero-shot transfer. 
The supervision ablation shows a similar trend. 
Dense-only training generalizes better than sparse-only training, but joint supervision remains best. 
Overall, the consistent ranking between EventKubric3D and TAPVid3D indicates that the proposed components are not merely exploiting the synthetic training distribution, but are also responsible for the observed zero-shot generalization.

\end{document}